%% file: ms.tex
\pdfoutput=1
\documentclass[11pt]{article}
\usepackage[a4paper,margin=2.5cm]{geometry}
\usepackage[utf8]{inputenc}
\usepackage[T1]{fontenc}
\usepackage{lmodern}
\usepackage{setspace}
\usepackage{graphicx}
\usepackage{booktabs}
\usepackage{multirow}
\usepackage{array}
\usepackage{float}
\usepackage{placeins}
\usepackage{ragged2e}
\usepackage{amsmath}
\usepackage{enumitem}
\usepackage[authoryear,round,sort]{natbib}
\usepackage{xcolor}
\usepackage[most]{tcolorbox}
\usepackage[hidelinks]{hyperref}
\usepackage{caption}
\raggedright

\hypersetup{pdftitle={The Bonn EEG dataset was never designed for epilepsy diagnosis},pdfauthor={Jeet Bandhu Lahiri and colleagues}}
\begin{document}
\begin{center}
{\LARGE\bfseries The Bonn EEG dataset was never designed for epilepsy diagnosis\par}
\vspace{0.6cm}
{\normalsize Jeet Bandhu Lahiri$^{a,*}$, Puneet Agarwal$^b$, Suman Kushwaha$^c$,\\
Mridula Singh$^c$, Siddharth Panwar$^a$\par}
\vspace{0.3cm}
{\small\setstretch{1.05}
$^a$School of Computing and Electrical Engineering, Indian Institute of Technology Mandi,\\
Kamand, Mandi, Himachal Pradesh 175075, India\par
$^b$Department of Neurology, Max Super Speciality Hospital,\\
1--2 Press Enclave Marg, Saket, New Delhi 110017, India\par
$^c$Department of Neurology, Institute of Human Behaviour and Allied Sciences,\\
Dilshad Garden, Delhi 110095, India\par
\vspace{0.2cm}
$^*$Correspondence: \href{mailto:d23146@students.iitmandi.ac.in}{d23146@students.iitmandi.ac.in}\par}
\end{center}
\vspace{0.2cm}
\begin{abstract}
\noindent We assessed whether high classification accuracy on the Bonn electroencephalography dataset translated to epilepsy-related discrimination in independent clinical scalp recordings. Ten open-source models underwent 10-fold cross-validation on 400 healthy scalp and interictal intracranial Bonn segments. Models trained on all Bonn segments were then tested on routine scalp recordings from five participants with epilepsy and five healthy controls. Models were also trained on 20 other participants from the clinical cohort and tested on unseen segments from either training participants or the ten held-out participants. All analyses used single-channel segments labeled by participant diagnosis. On Bonn, all models achieved an area under the receiver operating characteristic curve of 0.99--1.00, and nine achieved 90.5--99.0\% accuracy. External clinical accuracy was 36.0--43.5\%, with areas under the curve of 0.30--0.38. After clinical training, accuracy reached 97.0\% with participant overlap but was 42.7--49.0\% in held-out participants, with areas under the curve of 0.38--0.49. High Bonn classification accuracy did not generalize to this clinical cohort. Recording-modality confounding and unavailable participant identifiers prevent Bonn performance from establishing diagnostic validity. The small cohort and segment-based evaluation limit inference about patient-level performance. Clinical appraisal of automated epilepsy diagnosis should prioritize comparable recording conditions, participant-independent testing and uncertainty at the participant level.
\end{abstract}
\smallskip
{\small\textbf{Keywords:} epilepsy; electroencephalography; machine learning; external validation; data leakage; generalizability\par}
\clearpage
\section{Introduction}

Epilepsy is diagnosed clinically, with electroencephalography (EEG) as supporting evidence, and misdiagnosis remains common \citep{smith1999misdiagnosis}. Automated EEG analysis could make this support more objective and more widely available. Many engineering studies report high accuracy for classifying selected EEG segments, including healthy, interictal and ictal recordings \citep{sahani2021fpga,chen2023automated,islam2022epileptic,chanu2023automated,akut2019wavelet,hussein2019optimized,acharya2018automated}. Such segment-classification results do not, by themselves, establish the ability to diagnose epilepsy in a new patient. Clinicians encounter such claims as reviewers, editors and potential users, and need a way to evaluate them. Routine scalp EEG interpretation requires spatial context across electrodes and assessment of artifacts, while clinical validation of automated methods requires generalization to previously unseen patients.

A widely used resource in this literature is the Bonn EEG dataset \citep{andrzejak2001indications}. It was assembled to study nonlinear deterministic structure in brain electrical activity and its dependence on recording region and brain state; it was not intended for training or evaluating diagnostic systems. The dataset comprises five sets of 100 single-channel segments of 23.6~s. Sets A and B are scalp recordings from five healthy volunteers with eyes open and closed, sets C and D are interictal intracranial recordings from five patients with drug-resistant focal epilepsy, and set E contains ictal intracranial activity. Four properties make the dataset unsuitable for diagnostic modeling. First, diagnosis is fully confounded with recording modality. Every ``epileptic'' segment is intracranial and every ``healthy'' segment comes from the scalp, where the skull and scalp attenuate and spatially smooth the signal \citep{Nunez2005-qb,Panwar2019-kk}. A classifier can therefore separate the classes without learning anything about epilepsy. Second, each class comes from only five people and the segments carry no subject identifiers, so segment-level cross-validation cannot establish independence between training and test participants and may allow participant-specific information to influence both, a form of data leakage \citep{Luo2016-ri,kapoor2023leakage,brookshire2024leakage}. Third, each segment is a single channel from an unspecified electrode, so the spatial information on which clinical EEG interpretation depends is absent. Fourth, segments were selected to be free of artifacts, which routine recordings are not. All four properties are documented in a review of public EEG datasets \citep{wong2023eegdatasets}.

It is often argued that such failures belong to particular models and that stronger or more recent architectures would generalize. We tested this argument. Ten open-source models, ranging from a classic wavelet pipeline to a transformer and including a network developed for epileptic EEG patterns, were trained on the Bonn dataset and tested on routine scalp EEG from an independent clinical cohort. The same models were then trained on that cohort to compare testing with and without participant overlap under a common acquisition setting. This analysis addresses the validity of a benchmark evaluation strategy; it is not a validation of a patient-level diagnostic system. From the results, we derive six questions that clinicians, reviewers and editors can ask of any claim that AI diagnoses epilepsy from EEG.

\section{Methods}

\subsection{Data}
\textbf{Bonn dataset.} We used the contrast between healthy (sets A and B; 200 segments) and interictal (sets C and D; 200 segments) EEG, the Bonn contrast closest to the diagnostic question. Segments were resampled from 173.61~Hz to 125~Hz, giving 2,950 samples per \mbox{23.6-s} segment.

\textbf{Clinical cohort.} EEG recordings were collected from 30 participants between 2021 and 2024 in the Department of Neurology, Max Super Speciality Hospital, Saket, New Delhi, as part of a broader study \citep{lahiri2025jne}. These clinical recordings were previously analyzed using different models in that publication; the present study evaluates ten additional model implementations and compares evaluation designs. Fifteen participants had epilepsy, six with generalized tonic--clonic seizures and nine with focal to bilateral tonic--clonic seizures. All had had a seizure within the preceding 3~months, and in each case the diagnosis was confirmed by an epilepsy specialist on the basis of the clinical history and epileptiform activity on EEG, either spontaneous or provoked by hyperventilation or photic stimulation. The other 15 participants were healthy controls. Patients were aged 14--56~years (mean 35.5, standard deviation [SD] 12.1; eight women) and controls 16--68~years (mean 35.7, SD 16.3; five women); most participants were of Indian origin. Each participant underwent a routine EEG of 15--40~min, recorded with a 19-channel Natus system (international 10--20 electrode placement, referential montage, sampling rate 125~Hz). To match the Bonn format, each recording was divided into non-overlapping \mbox{23.6-s} epochs, and each channel of an epoch was treated as a separate single-channel segment. This yielded 38,930 segments (741--1,938 per participant), each labeled with its participant identifier. Both datasets were band-pass filtered (0.5--40~Hz) and normalized in the same way (Appendix~S1).

\subsection{Models}
We selected ten models that have a peer-reviewed description and open-source code, accept single-channel EEG, and together represent the methods applied to the Bonn dataset. Four were feature-based classifiers: catch22 time-series features with a random forest \citep{lubba2019catch22}; a set of EEG features (Hjorth parameters, entropies, fractal dimensions, band powers and others) with a support vector machine \citep{mnefeatures}; discrete wavelet transform statistics, a classic feature set for the Bonn dataset \citep{subasi2007wavelet}, with a $k$-nearest-neighbor classifier; and MiniRocket random convolutional features with a ridge classifier \citep{dempster2021minirocket,middlehurst2024aeon}. Six were deep neural networks trained from scratch \citep{braindecode}: ShallowConvNet and Deep4Net \citep{schirrmeister2017deep}; EEGNet \citep{lawhern2018eegnet}; a temporal convolutional network developed for EEG pathology detection \citep{gemein2020machine}; SPaRCNet, developed to classify seizures and rhythmic and periodic patterns \citep{jing2023sparcnet}; and EEG Conformer, a convolutional transformer \citep{song2023conformer}. The networks had between about 4,000 and 2.1 million parameters (Table~S1). Models used reference implementations and the settings in Appendix~S2. No study-specific hyperparameter search was performed; MiniRocket retained its built-in cross-validation for ridge-penalty selection. All networks were trained with one common recipe. The with-leakage test of Experiment~2 served as a positive control, showing that this recipe was sufficient to fit the data.

\subsection{Experiments}
\textbf{Experiment 1: training on Bonn, testing on clinical EEG.} Each model was evaluated by stratified 10-fold cross-validation on the 400 Bonn segments, the design customary in the literature. A model trained on all 400 Bonn segments was then tested on 400 clinical segments (200 per class) drawn at random from five patients and five controls.

\textbf{Experiment 2: training on clinical EEG, with and without subject leakage.} Models were trained on 11,000 segments per class from the other ten patients and ten controls. Each trained model was tested twice: \emph{with leakage}, on 1,000 unused segments per class from the same 20 participants, which reproduces the lack of participant separation in segment-level splitting; and \emph{without leakage}, on 1,000 segments per class from the ten held-out participants, which tests generalization to unseen participants. The prediction unit remained a single-channel segment, not a patient-level diagnosis.

\subsection{Statistics}
We report segment-level accuracy, sensitivity (with epilepsy as the positive class), specificity and the area under the receiver operating characteristic curve (AUC). For Bonn cross-validation, we report the mean across folds with a descriptive 95\% $t$-interval; the folds share training observations and are not independent replications. For test sets, 95\% confidence intervals (CIs) were obtained by nonparametric bootstrap over segments (1,000 resamples). These intervals reflect segment resampling conditional on the selected participants. They ignore within-participant dependence and must not be interpreted as participant-level uncertainty or used to establish population-level differences from chance. Participant-level score summaries are given in Table~S3. Both experiments used the same ten held-out participants, so their external tests are not independent replications. Software and settings are listed in Appendix~S2.

\section{Results}

\subsection{Experiment 1: training on Bonn, testing on clinical EEG}
On Bonn, all ten models separated healthy from interictal segments almost perfectly, with AUCs of 0.99--1.00 (Table~\ref{tab:exp1}; Table~S2). Nine models reached an accuracy of 90.5--99.0\%. Deep4Net reached 75.0\% despite an AUC of at least 0.99 in every fold; its ranking performance was high, but the default decision threshold gave lower accuracy.

On the clinical cohort, all point estimates of accuracy were below 50\% (Figure~\ref{fig:summary}a; Figure~S1). Accuracy ranged from 36.0\% to 43.5\%, with segment-bootstrap 95\% CIs also below 50\%, and AUC ranged from 0.30 to 0.38. The errors differed between models. SPaRCNet and MiniRocket classified most clinical segments as epileptic (sensitivity 84.5\% and 68.5\%, specificity 2.5\% and 14.5\%), whereas Deep4Net classified most as healthy (sensitivity 4.5\%, specificity 78.0\%). In the remaining seven models, sensitivity and specificity both lay between 27.5\% and 51.5\%. These are descriptive results from ten held-out participants; the segment-based intervals do not establish below-chance performance in the wider patient population.

\begin{table}[htbp]
\centering\setstretch{1.1}
\caption{Experiment 1: models trained on the Bonn dataset (healthy sets A and B versus interictal sets C and D). Left, stratified 10-fold cross-validation on Bonn (mean over folds). Right, models trained on all Bonn segments and tested on 400 clinical segments from five patients with epilepsy and five controls. Accuracy, sensitivity and specificity are given in percent; 95\% confidence intervals are given in Table~S2. Abbreviations: Acc, accuracy; AUC, area under the receiver operating characteristic curve; CV, cross-validation; DWT, discrete wavelet transform; $k$-NN, $k$-nearest neighbors; RF, random forest; Sens, sensitivity; Spec, specificity; SVM, support vector machine; TCN, temporal convolutional network.}
\label{tab:exp1}
\resizebox{\textwidth}{!}{\input{tables/table1_exp1.tex}}
\end{table}

\subsection{Experiment 2: training on clinical EEG}
\begin{figure}[htbp]
\centering
\includegraphics[width=\textwidth]{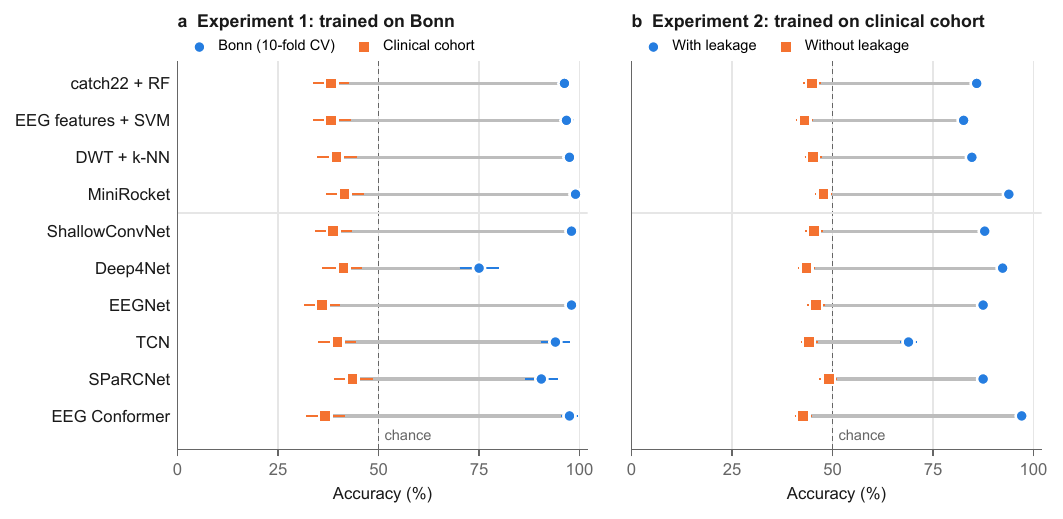}
\caption{Accuracy of the ten models in both experiments. (a) Models trained on the Bonn dataset, evaluated by 10-fold cross-validation on Bonn (circles; 95\% $t$-interval over folds) and tested on clinical scalp EEG (squares; bootstrap 95\% confidence interval). (b) Models trained on the clinical cohort and tested on unseen segments from training participants (with leakage, circles) or on new participants (without leakage, squares). Feature-based classifiers are shown above the horizontal line and deep networks below it. The dashed line marks chance (50\%).}
\label{fig:summary}
\end{figure}

\begin{figure}[htbp]
\centering
\includegraphics[width=\textwidth]{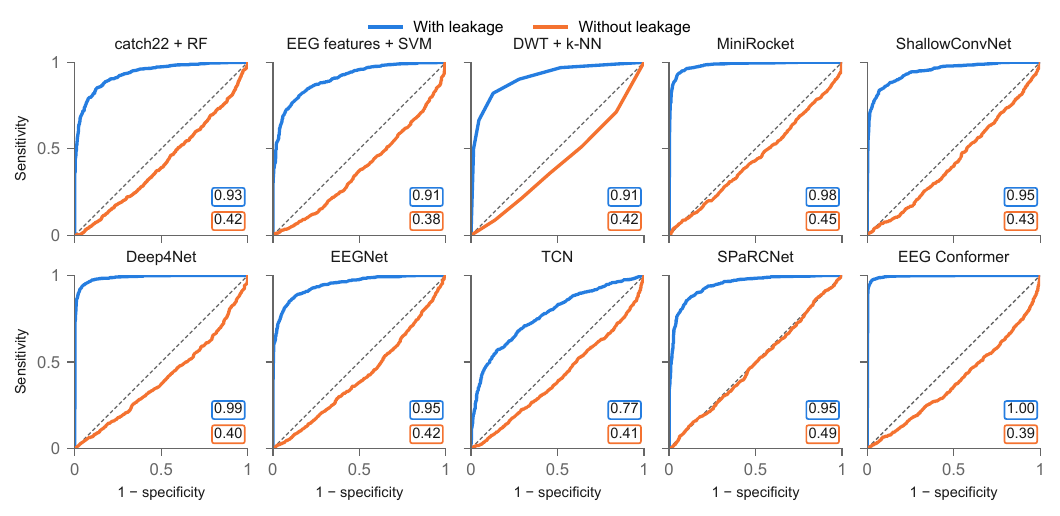}
\caption{Receiver operating characteristic curves of the models trained on the clinical cohort, tested with leakage (blue) and without leakage (orange). Boxed numbers give the area under the curve.}
\label{fig:roc}
\end{figure}

Trained on clinical EEG, the models appeared accurate when tested on unseen segments from participants already represented in training (Table~\ref{tab:exp2}; Figures~\ref{fig:summary}b and \ref{fig:roc}). For nine models, accuracy was 82.6--97.0\% and AUC was 0.91--1.00; the temporal convolutional network reached 68.9\% (AUC 0.77). On participants not seen in training, the same models reached an accuracy of 42.7--49.0\% and an AUC of 0.38--0.49, and the highest segment-level upper confidence limit for accuracy was 51.2\%. Segment-level sensitivity among held-out participants was 17.8--44.4\%. The largest drop occurred in the largest model, EEG Conformer, whose accuracy fell from 97.0\% to 42.7\%.

\begin{table}[htbp]
\centering\setstretch{1.1}
\caption{Experiment 2: models trained on 11,000 segments per class from ten patients and ten controls of the clinical cohort and tested on 1,000 segments per class, either from the same participants (with leakage) or from ten participants not seen in training (without leakage). Values in brackets are bootstrap 95\% confidence intervals. Abbreviations as in Table~\ref{tab:exp1}.}
\label{tab:exp2}
\resizebox{\textwidth}{!}{\input{tables/table2_exp2.tex}}
\end{table}

\FloatBarrier

\section{Discussion}

All ten models, selected to represent methods applied to the Bonn dataset, separated its classes almost perfectly (AUC $\geq$0.99), but this performance did not transfer to the independent clinical scalp recordings examined here. When trained on clinical EEG, every model appeared accurate only as long as the test segments came from patients already seen during training. This held for engineered features and for end-to-end learning, for networks with 4,000 and with 2 million parameters, for a 2007 wavelet pipeline and a 2023 transformer, and for generic architectures as well as one developed for seizure patterns. The consistency across these implementations shows that high Bonn performance alone does not establish clinical generalizability. It does not establish that every architecture or training strategy would fail on a larger clinical cohort.

\subsection{Interpretation of Bonn classification accuracy} Two features of the dataset permit high accuracy without requiring disease-specific discrimination. First, recording modality is completely confounded with diagnosis. Intracranial and scalp EEG differ in amplitude, spectral content and spatial scale regardless of the patient's condition \citep{Nunez2005-qb}, so ``epileptic versus healthy'' cannot be distinguished from ``intracranial versus scalp''. Because the confound is complete, its contribution cannot be isolated within Bonn. The external test examines transfer under several simultaneous changes, including recording modality, acquisition conditions and population; it does not identify the separate causal contribution of each change. Second, with five people per class and no subject identifiers, segment-level cross-validation cannot distinguish generalization to new people from recognition of participant-specific recording characteristics. The clinical results show that whatever the models learned from Bonn did not transfer to patients. A model that had learned only the difference between scalp and intracranial EEG would be expected to label every clinical scalp segment as healthy, and only Deep4Net came close to doing so. Routine scalp EEG contains artifacts and was recorded with different equipment, so it lies outside the range of the selected Bonn segments, and the models extrapolated to it in different directions (Table~\ref{tab:exp1}).

Clinical AUC point estimates were below 0.5 for every model in both experiments. This should not be interpreted as evidence of a reversed disease signal. The participant-level summaries showed a recurring pattern: three of the five controls (H11--H13) received higher scores than three of the five patients (E11--E13), whether the models had been trained on Bonn or on clinical EEG (Table~S3). With five people per class, participant-specific EEG characteristics can strongly influence the ranking of the groups. These summaries are consistent with such an influence, but do not identify which signal characteristics drove the predictions. With participant overlap, those characteristics can support classification because each training participant's EEG is associated with that participant's label. The finding also shows that segment-level metrics, and CIs computed over thousands of correlated segments, overstate the evidence that a study of a few individuals can provide.

The near-chance results without leakage also reflect the difficulty of the clinical task in this format. Interictal epileptiform discharges are intermittent, and a routine EEG may show none even in a person with epilepsy \citep{pillai2006interictal}. A \mbox{23.6-s} single-channel segment may contain no epileptiform activity although it carries the participant's diagnosis as its label; segment-level epileptiform-discharge annotations were not used in this study. Consequently, classification of these labels differs from detecting epileptiform discharges, and its relationship to a clinical diagnosis requires separate validation.

\subsection{Participant separation and benchmark validity} Experiment~2 shows that, when subject identity is known, the same models and training recipe yield Bonn-like accuracy for test segments from training patients and near-chance accuracy for new patients. On Bonn, this comparison is impossible, because segments cannot be assigned to individuals; even if they could, five individuals per class would allow only a very small subject-independent test. Widely circulated re-packagings make matters worse. The ``Epileptic Seizure Recognition'' file of the University of California, Irvine (UCI) Machine Learning Repository, for example, divides each \mbox{23.6-s} segment into 23 chunks of about 1~s, so a random split places adjacent seconds of the same recording in the training and test sets.

\subsection{Implications for seizure detection and prediction}
The present experiments assessed healthy-versus-interictal classification, not seizure detection or prediction. The dataset design nevertheless limits what its other contrasts can establish. The popular contrast between healthy and ictal EEG (set A versus set E) has the same scalp-versus-intracranial confound. The contrasts between interictal and ictal EEG (set C or D versus set E) are matched in modality and can illustrate segment classification, but the five unidentified patients and selected epochs do not establish participant-independent performance in continuous clinical monitoring. Seizure prediction requires long, continuous recordings that contain preictal periods. Bonn consists of isolated \mbox{23.6-s} segments without temporal context or preictal data, so it cannot support prediction claims under any evaluation design.

\subsection{Implications for clinical neurophysiology}
Bonn classification accuracy should not be presented as validation of clinical epilepsy diagnosis. Seizure-detection claims require evaluation beyond its selected segments, and seizure-prediction claims require data with appropriate temporal context. When it is used to illustrate signal-processing methods, results should be presented as such and not as evidence of clinical performance. The two mechanisms described here are not specific to Bonn: any study can inflate accuracy if recording conditions differ between groups or if the same patients contribute to both training and test data. Box~1 summarizes these points as six questions to ask of any study that claims AI can diagnose epilepsy from EEG. Clinical studies should also follow the TRIPOD+AI reporting guideline \citep{Collins2024-ao} and, for seizure detection, the SzCORE evaluation framework \citep{Dan2025-qf}.

\par\medskip
\begin{minipage}{\textwidth}
\begin{tcolorbox}[enhanced, breakable, colback=gray!6, colframe=gray!60, boxrule=0.6pt, arc=2pt,
  left=6pt, right=6pt, top=4pt, bottom=4pt, fonttitle=\bfseries, coltitle=black, colbacktitle=gray!18,
  title={Box 1. Six questions to ask of a claim that AI can diagnose epilepsy from EEG}]
\setstretch{1.1}\small
\begin{enumerate}[leftmargin=*, itemsep=3pt]
\item \textbf{Which data were used?} If the model was developed or tested on the Bonn dataset, or on a re-packaging of it such as the UCI ``Epileptic Seizure Recognition'' file, its accuracy is not evidence of diagnostic ability.
\item \textbf{Were patients and controls recorded in the same way?} If diagnosis coincides with recording technique, equipment, montage or site (for example, intracranial versus scalp EEG, or patients and controls from different hospitals), the model may detect the recording instead of the disease.
\item \textbf{Did any test patient contribute to the training data?} Splitting data by segment, epoch or window instead of by person, including $k$-fold cross-validation over segments, can inflate accuracy. Every test patient should be unseen during training and model selection.
\item \textbf{How many people were tested?} Count people, not segments. Thousands of segments from ten people provide evidence about ten people, and uncertainty should be reported at the level of the person.
\item \textbf{Was the model tested on an independent cohort?} Performance should be reported, without retraining, on data from another site or time period.
\item \textbf{Does the comparison match the clinical question?} Distinguishing epilepsy from health does not establish performance against syncope, functional seizures and other mimics, which is the decision clinicians face. Claims of seizure prediction require long, continuous recordings that include preictal periods.
\end{enumerate}
\end{tcolorbox}
\end{minipage}
\par\medskip
\subsection{Limitations} The clinical cohort is small (30 participants) and comes from a single center. Each experiment used one subject split and one random seed, and the segment-level bootstrap ignores the correlation between segments of the same participant, so it understates participant-level uncertainty. Apart from built-in ridge-penalty selection, models were not tuned, so the study does not compare their best achievable clinical performance. Hyperparameter optimization and alternative multichannel methods remain untested. The single-channel decomposition reproduces the Bonn format and is not how a clinical diagnostic model would be built, and the controls were healthy volunteers, not patients with conditions that mimic epilepsy. The available cohort was not designed to provide a precise estimate of diagnostic accuracy in a target clinical population. Sex- or gender-stratified performance was not evaluated, limiting assessment of subgroup generalizability. The observed results should therefore be interpreted as a demonstration of benchmark-transfer limitations under this design, rather than as an estimate of the limits of automated diagnosis. Larger multicenter scalp EEG cohorts with participant identifiers, including patients with epilepsy mimics, are needed to establish what automated diagnosis can achieve.

\section{Conclusions}
The Bonn dataset remains useful for studying signal properties and illustrating classification methods. In this study, high accuracy across ten model implementations did not generalize to independent clinical scalp recordings. Its recording-modality confound and lack of participant identifiers prevent Bonn accuracy alone from validating epilepsy diagnosis. Clinical validation requires appropriately acquired data, separation of participants between training and testing, and uncertainty estimates that reflect the number of people studied.

\setstretch{1.2}
\section*{Data and code availability}
The Bonn dataset is publicly available from the Department of Epileptology, University Hospital Bonn. The clinical EEG data are openly available on the Open Science Framework (OSF; \url{https://doi.org/10.17605/OSF.IO/CA7YP}). All code, including the fixed data splits, model configurations and analysis scripts, is available at \url{https://github.com/jeetblahiri/bonn-epilepsy-diagnosis}.

\paragraph{AI assistance.} Claude Code (Anthropic) and OpenAI Codex (OpenAI) assisted with code development and manuscript preparation; Codex assisted with this revision. The authors reviewed the work and take responsibility for its content.

\bibliographystyle{elsarticle-harv}
\bibliography{references}

\clearpage
\newgeometry{margin=2.2cm}
\setstretch{1.2}
\setcounter{table}{0}\setcounter{figure}{0}
\renewcommand{\thetable}{S\arabic{table}}\renewcommand{\theHtable}{S\arabic{table}}
\renewcommand{\thefigure}{S\arabic{figure}}\renewcommand{\theHfigure}{S\arabic{figure}}
\section*{Supplementary material}

\section*{Appendix S1. Data, preprocessing and splits}

\textbf{Bonn dataset.} Sets A and B (scalp EEG, five healthy volunteers, eyes open and eyes closed) formed the healthy class and sets C and D (interictal intracranial EEG, five patients) the epilepsy class, 200 segments each. Each segment (4,097 samples at 173.61~Hz, 23.6~s) was resampled to 125~Hz (2,950 samples).

\textbf{Clinical recordings.} Recordings were stored as EDF files at 125~Hz. Only the 19 standard electrodes of the international 10--20 system were used (Fp1, Fp2, F7, F3, Fz, F4, F8, T3, C3, Cz, C4, T4, T5, P3, Pz, P4, T6, O1, O2), in the referential montage of the recording system. A fourth-order Butterworth band-pass filter (0.5--40~Hz) was applied forward and backward (zero phase) to each continuous channel. Recordings were then divided into non-overlapping epochs of 2,950 samples (23.6~s), and each channel of each epoch became a separate single-channel segment, reproducing the format of the Bonn dataset. Segments with zero variance were excluded; this affected one channel (F4) of one control, which was flat throughout the recording (77 segments). The final set comprised 38,930 segments from 2,053 epochs (741--1,938 segments per participant).

\textbf{Normalization.} Bonn segments were filtered with the same band-pass filter. Every segment of both datasets was then z-scored (zero mean, unit variance).

\textbf{Splits.} Five patients and five controls (E11--E15 and H11--H15) were held out from all training on clinical data. In Experiment~1, the external test set consisted of 200 segments per class drawn at random from these ten participants. In Experiment~2, segments of the other 20 participants were shuffled within each class; 1,000 per class formed the with-leakage test set and 11,000 per class the training set. The without-leakage test set consisted of 1,000 segments per class drawn at random from the ten held-out participants. All splits used a fixed seed (42) and were identical for every model. Within each experiment, no segment appears in both training and test sets. The external test sets in the two experiments draw on the same held-out participants and are not independent replications. The training and with-leakage test sets share participants and may share simultaneous epochs on different channels. The resulting difference from participant-independent testing therefore reflects both participant overlap and possible within-epoch dependence; these contributions were not separated.

\section*{Appendix S2. Models, training and evaluation}

\textbf{Models.} Table~\ref{tab:models} lists the models, their implementations and settings. Feature-based classifiers used the default settings of their libraries except where stated. Deep networks used the default architecture of the braindecode reference implementation with one input channel of 2,950 samples and two output classes.

\textbf{Training of deep networks.} All networks shared one recipe: AdamW optimizer (learning rate $10^{-3}$, weight decay $10^{-2}$), one-cycle learning-rate schedule (10\% warm-up, cosine annealing), cross-entropy loss, a fixed number of epochs without early stopping (40 epochs, batch size 32, for the 360--400 Bonn segments; 15 epochs, batch size 64, for the 22,000 clinical training segments), and weights from the final epoch. The random seed was fixed at 42. No study-specific hyperparameter search was performed; MiniRocket retained built-in ridge-penalty selection; the with-leakage test in Experiment~2 shows that the recipe is sufficient to fit the data.

\textbf{Decision thresholds.} Probabilistic outputs (deep networks, random forest, $k$-nearest neighbors) were thresholded at 0.5; decision functions (support vector machine, ridge classifier) at 0. AUC is threshold-free.

\textbf{Experiment 1.} Bonn segments were split by stratified 10-fold cross-validation (shuffled, seed 42); metrics were computed per fold and summarized as mean and descriptive 95\% $t$-interval (9 degrees of freedom). Folds share training observations, so these intervals do not represent independent replications. For the external test, each model was refitted on all 400 Bonn segments.

\textbf{Confidence intervals.} Test-set 95\% confidence intervals were obtained by resampling test segments with replacement (1,000 resamples) and taking the 2.5th and 97.5th percentiles. Because segments of the same participant are correlated, these intervals describe segment-level sampling variability and understate participant-level uncertainty.

\textbf{Participant-level analysis (Table~\ref{tab:subjects}).} For each model and each test set drawn from the ten held-out participants, segment scores were converted to percentile ranks within that test set and averaged per participant. Table~\ref{tab:subjects} reports the mean (SD) of these participant scores across the ten models, and the participant-level AUC computed from them (five patients versus five controls).

\textbf{Software and hardware.} Python 3.12, PyTorch 2.15, braindecode 2.1.0, aeon 1.6.0, MNE-Python 1.13, MNE-Features 0.3.2, PyWavelets 1.10, scikit-learn 1.9, SciPy 1.17, NumPy 2.3 and pandas 3.0; exact versions are pinned in the code repository (\url{https://github.com/jeetblahiri/bonn-epilepsy-diagnosis}). Experiments ran on an Apple M5 computer (10-core CPU, integrated GPU through Metal Performance Shaders, 32~GB memory); all experiments together took about 90~minutes.

\begin{table}[p]
\centering
\caption{The ten models. Parameter counts are for one input channel of 2,950 samples and two output classes.}
\label{tab:models}
\small
\renewcommand{\arraystretch}{1.25}
\begin{tabular}{>{\raggedright}p{2.6cm} >{\raggedright}p{2.4cm} >{\raggedright}p{3.0cm} >{\raggedright\arraybackslash}p{6.6cm}}
\toprule
Model & Original description & Implementation & Features / architecture and classifier \\
\midrule
\multicolumn{4}{l}{\textit{Feature-based classifiers}} \\
catch22 + RF & Lubba et al., 2019 & aeon 1.6 (Catch22), scikit-learn & 22 canonical time-series features; random forest, 500 trees \\
EEG features + SVM & MNE-Features & MNE-Features 0.3, scikit-learn & 27 features: line length, Hjorth mobility and complexity, spectral and SVD entropy, Higuchi and Katz fractal dimension, Hurst exponent, skewness, kurtosis, zero crossings, peak-to-peak amplitude, decorrelation time, relative power (0.5--4, 4--8, 8--13, 13--30, 30--40~Hz), spectral edge frequencies (50, 80, 95\%), wavelet energies; standardized; RBF support vector machine ($C=1$, $\gamma$ = scale) \\
DWT + $k$-NN & Subasi, 2007 & PyWavelets 1.10, scikit-learn & Daubechies-4, five levels; per sub-band mean absolute value, mean power and SD, plus ratios of mean absolute values of adjacent sub-bands (23 features); standardized; $k$-nearest neighbors, $k=5$ \\
MiniRocket & Dempster et al., 2021 & aeon 1.6 (MiniRocket), scikit-learn & 10,000 random convolution kernels; standardized; ridge classifier with internal cross-validation over 10 regularization values ($10^{-3}$--$10^{3}$) \\
\midrule
\multicolumn{4}{l}{\textit{Deep neural networks (braindecode 2.1, trained from scratch)}} \\
ShallowConvNet & Schirrmeister et al., 2017 & ShallowFBCSPNet & Temporal and spatial convolution, squaring, mean pooling, log; 18,002 parameters \\
Deep4Net & Schirrmeister et al., 2017 & Deep4Net & Four convolution--max-pooling blocks; 276,552 parameters \\
EEGNet & Lawhern et al., 2018 & EEGNet & Temporal, depthwise and separable convolutions; 4,066 parameters \\
TCN & Gemein et al., 2020 & BDTCN & Temporal convolutional network with dilated residual blocks, developed for EEG pathology detection; 23,132 parameters \\
SPaRCNet & Jing et al., 2023 & SPARCNet & One-dimensional densely connected convolutional network, developed for seizures and rhythmic and periodic patterns; 1,220,550 parameters \\
EEG Conformer & Song et al., 2023 & EEGConformer & Convolutional tokenizer followed by transformer self-attention layers; 2,087,106 parameters \\
\bottomrule
\end{tabular}
\end{table}

\begin{table}[p]
\centering
\caption{Experiment 1 with 95\% confidence intervals. (a) Bonn: mean over the ten cross-validation folds with $t$-interval (upper bounds truncated at 100\% or 1.000). (b) Clinical cohort: estimate with bootstrap 95\% CI over 400 test segments.}
\label{tab:exp1ci}
\small
\input{tables/tableS2_exp1_ci.tex}
\end{table}

\begin{table}[p]
\centering
\caption{Participant-level view of the test sets drawn from the ten held-out participants. Values are the mean percentile rank of each participant's segment scores within the test set (higher means scored as more epileptic), given as mean (SD) across the ten models. The last row gives the participant-level AUC (five patients versus five controls), median and range across models. In both experiments, controls H11--H13 received higher scores than patients E11--E13; this pattern illustrates the influence that a small number of participants can have on segment-level AUC and does not establish a reversed disease signal.}
\label{tab:subjects}
\small
\input{tables/tableS3_subjects.tex}
\end{table}

\begin{figure}[p]
\centering
\includegraphics[width=\textwidth]{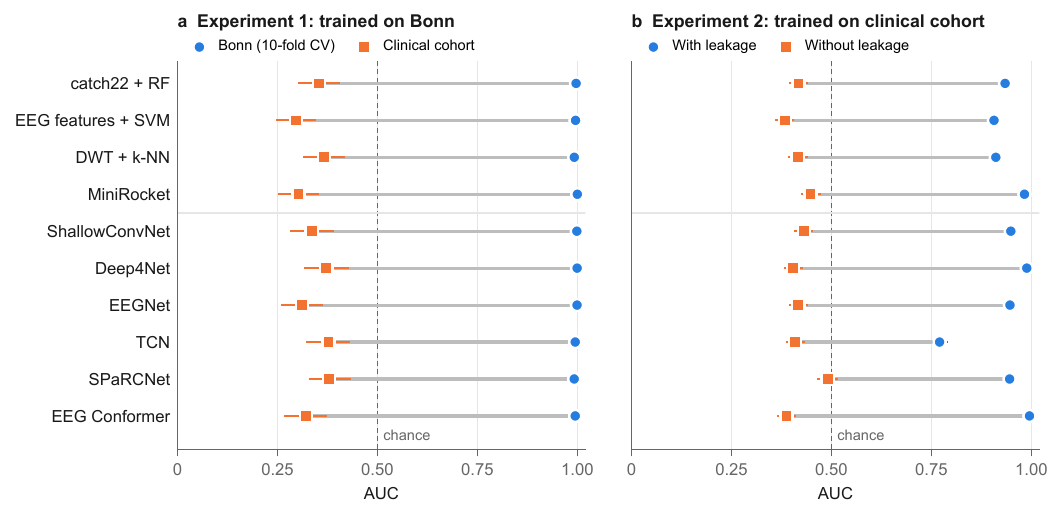}
\caption{As Figure~1 of the main text, but showing the area under the receiver operating characteristic curve (AUC). (a) Models trained on the Bonn dataset: 10-fold cross-validation on Bonn (circles) and testing on clinical scalp EEG (squares). (b) Models trained on the clinical cohort, tested with leakage (circles) and without leakage (squares). Error bars: 95\% confidence intervals. The dashed line marks chance (0.5).}
\label{fig:auc}
\end{figure}

\end{document}

%% file: tables/table1_exp1.tex
\begin{tabular}{llcccccccc}
\hline
 & & \multicolumn{4}{c}{Bonn, 10-fold CV} & \multicolumn{4}{c}{Clinical cohort (external)} \\
\cline{3-10}
Model & Family & Acc & Sens & Spec & AUC & Acc & Sens & Spec & AUC \\
\hline
catch22 + RF & Feature & 96.2 & 96.0 & 96.5 & 1.00 & 38.2 & 42.0 & 34.5 & 0.35 \\
EEG features + SVM & Feature & 96.7 & 97.5 & 96.0 & 1.00 & 38.2 & 39.5 & 37.0 & 0.30 \\
DWT + k-NN & Feature & 97.5 & 97.5 & 97.5 & 0.99 & 39.5 & 51.5 & 27.5 & 0.37 \\
MiniRocket & Feature & 99.0 & 99.0 & 99.0 & 1.00 & 41.5 & 68.5 & 14.5 & 0.30 \\
ShallowConvNet & Deep & 98.0 & 97.0 & 99.0 & 1.00 & 38.8 & 41.5 & 36.0 & 0.34 \\
Deep4Net & Deep & 75.0 & 50.0 & 100.0 & 1.00 & 41.2 & 4.5 & 78.0 & 0.37 \\
EEGNet & Deep & 98.0 & 97.0 & 99.0 & 1.00 & 36.0 & 31.5 & 40.5 & 0.31 \\
TCN & Deep & 94.0 & 97.0 & 91.0 & 0.99 & 39.8 & 37.0 & 42.5 & 0.38 \\
SPaRCNet & Deep & 90.5 & 96.5 & 84.5 & 0.99 & 43.5 & 84.5 & 2.5 & 0.38 \\
EEG Conformer & Deep & 97.5 & 96.0 & 99.0 & 0.99 & 36.8 & 38.0 & 35.5 & 0.32 \\
\hline
\end{tabular}

%% file: tables/table2_exp2.tex
\begin{tabular}{llcccc}
\hline
Model & Test set & Accuracy (\%) & Sensitivity (\%) & Specificity (\%) & AUC \\
\hline
catch22 + RF & With leakage & 85.9 [84.3--87.4] & 83.5 [81.2--85.7] & 88.2 [86.1--90.2] & 0.93 [0.92--0.94] \\
 & Without leakage & 44.9 [42.7--47.1] & 32.5 [29.7--35.4] & 57.2 [54.4--60.2] & 0.42 [0.39--0.44] \\
\hline
EEG features + SVM & With leakage & 82.6 [81.0--84.3] & 76.6 [74.0--79.1] & 88.6 [86.6--90.5] & 0.91 [0.89--0.92] \\
 & Without leakage & 43.0 [40.9--45.2] & 24.2 [21.6--26.9] & 61.8 [59.0--64.8] & 0.38 [0.36--0.41] \\
\hline
DWT + k-NN & With leakage & 84.7 [83.0--86.2] & 82.1 [79.5--84.5] & 87.2 [85.2--89.2] & 0.91 [0.90--0.92] \\
 & Without leakage & 45.1 [43.0--47.3] & 35.7 [32.9--38.7] & 54.6 [51.5--57.6] & 0.42 [0.39--0.44] \\
\hline
MiniRocket & With leakage & 93.8 [92.8--94.9] & 92.3 [90.6--93.9] & 95.4 [94.0--96.6] & 0.98 [0.98--0.99] \\
 & Without leakage & 47.8 [45.6--49.9] & 21.1 [18.7--23.5] & 74.4 [71.6--76.8] & 0.45 [0.42--0.47] \\
\hline
ShallowConvNet & With leakage & 87.8 [86.5--89.2] & 85.5 [83.4--87.6] & 90.2 [88.4--92.0] & 0.95 [0.94--0.96] \\
 & Without leakage & 45.4 [43.2--47.6] & 17.8 [15.5--20.3] & 73.0 [70.0--75.7] & 0.43 [0.41--0.46] \\
\hline
Deep4Net & With leakage & 92.3 [91.1--93.5] & 98.0 [97.1--98.8] & 86.6 [84.4--88.8] & 0.99 [0.99--0.99] \\
 & Without leakage & 43.5 [41.5--45.7] & 44.4 [41.5--47.3] & 42.7 [39.6--45.8] & 0.40 [0.38--0.43] \\
\hline
EEGNet & With leakage & 87.5 [86.0--88.9] & 83.5 [81.2--85.8] & 91.4 [89.5--93.2] & 0.95 [0.94--0.96] \\
 & Without leakage & 45.9 [43.6--48.1] & 21.2 [18.6--23.7] & 70.6 [67.7--73.5] & 0.42 [0.39--0.44] \\
\hline
TCN & With leakage & 68.9 [66.9--71.1] & 72.3 [69.5--75.1] & 65.5 [62.6--68.6] & 0.77 [0.75--0.79] \\
 & Without leakage & 44.1 [42.1--46.4] & 44.0 [41.1--46.9] & 44.2 [41.2--47.3] & 0.41 [0.39--0.43] \\
\hline
SPaRCNet & With leakage & 87.5 [86.0--88.9] & 87.4 [85.3--89.4] & 87.5 [85.5--89.7] & 0.95 [0.94--0.95] \\
 & Without leakage & 49.0 [46.7--51.2] & 32.3 [29.4--35.5] & 65.8 [62.9--68.7] & 0.49 [0.46--0.52] \\
\hline
EEG Conformer & With leakage & 97.0 [96.3--97.8] & 97.5 [96.5--98.5] & 96.6 [95.4--97.7] & 1.00 [0.99--1.00] \\
 & Without leakage & 42.7 [40.6--44.9] & 32.5 [29.5--35.5] & 52.9 [49.9--56.0] & 0.39 [0.36--0.41] \\
\hline
\end{tabular}

%% file: tables/tableS2_exp1_ci.tex
\begin{tabular}{lcccc}
\hline
\multicolumn{5}{l}{\textit{(a) Bonn, 10-fold cross-validation: mean [95\% $t$-interval]}} \\
\hline
Model & Accuracy (\%) & Sensitivity (\%) & Specificity (\%) & AUC \\
\hline
catch22 + RF & 96.2 [94.5--98.0] & 96.0 [93.2--98.8] & 96.5 [92.7--100.0] & 0.997 [0.993--1.000] \\
EEG features + SVM & 96.7 [94.9--98.6] & 97.5 [95.0--100.0] & 96.0 [92.7--99.3] & 0.996 [0.988--1.000] \\
DWT + k-NN & 97.5 [96.3--98.7] & 97.5 [95.6--99.4] & 97.5 [95.0--100.0] & 0.992 [0.984--1.000] \\
MiniRocket & 99.0 [98.1--99.9] & 99.0 [97.5--100.0] & 99.0 [97.5--100.0] & 1.000 [1.000--1.000] \\
ShallowConvNet & 98.0 [96.6--99.4] & 97.0 [94.5--99.5] & 99.0 [97.5--100.0] & 0.999 [0.997--1.000] \\
Deep4Net & 75.0 [70.2--79.8] & 50.0 [40.3--59.7] & 100.0 [100.0--100.0] & 1.000 [0.999--1.000] \\
EEGNet & 98.0 [96.6--99.4] & 97.0 [94.5--99.5] & 99.0 [97.5--100.0] & 0.999 [0.998--1.000] \\
TCN & 94.0 [90.3--97.7] & 97.0 [95.2--98.8] & 91.0 [84.3--97.7] & 0.995 [0.990--0.999] \\
SPaRCNet & 90.5 [86.5--94.5] & 96.5 [90.9--100.0] & 84.5 [76.5--92.5] & 0.992 [0.987--0.998] \\
EEG Conformer & 97.5 [95.4--99.6] & 96.0 [92.3--99.7] & 99.0 [97.5--100.0] & 0.995 [0.988--1.000] \\
\hline
\multicolumn{5}{l}{} \\
\multicolumn{5}{l}{\textit{(b) Clinical cohort, trained on all Bonn segments: estimate [bootstrap 95\% CI]}} \\
\hline
Model & Accuracy (\%) & Sensitivity (\%) & Specificity (\%) & AUC \\
\hline
catch22 + RF & 38.2 [33.8--42.8] & 42.0 [35.8--49.0] & 34.5 [28.0--41.1] & 0.35 [0.30--0.41] \\
EEG features + SVM & 38.2 [33.7--43.2] & 39.5 [33.3--46.3] & 37.0 [30.7--43.9] & 0.30 [0.25--0.35] \\
DWT + k-NN & 39.5 [34.7--44.8] & 51.5 [44.2--58.9] & 27.5 [21.4--34.0] & 0.37 [0.31--0.42] \\
MiniRocket & 41.5 [37.0--46.5] & 68.5 [61.9--75.0] & 14.5 [9.7--19.2] & 0.30 [0.25--0.35] \\
ShallowConvNet & 38.8 [34.2--43.5] & 41.5 [35.1--48.3] & 36.0 [29.4--42.5] & 0.34 [0.28--0.39] \\
Deep4Net & 41.2 [36.0--46.0] & 4.5 [1.6--7.5] & 78.0 [72.0--83.9] & 0.37 [0.32--0.43] \\
EEGNet & 36.0 [31.5--40.5] & 31.5 [25.1--38.2] & 40.5 [34.2--47.1] & 0.31 [0.26--0.36] \\
TCN & 39.8 [35.0--44.5] & 37.0 [30.4--43.9] & 42.5 [35.8--49.5] & 0.38 [0.32--0.43] \\
SPaRCNet & 43.5 [39.0--48.5] & 84.5 [79.7--89.4] & 2.5 [0.5--4.7] & 0.38 [0.33--0.43] \\
EEG Conformer & 36.8 [32.0--41.8] & 38.0 [31.3--45.1] & 35.5 [28.7--42.5] & 0.32 [0.27--0.38] \\
\hline
\end{tabular}

%% file: tables/tableS3_subjects.tex
\begin{tabular}{llcc}
\hline
Participant & Group & Exp.~1 (trained on Bonn) & Exp.~2 (without leakage) \\
\hline
E11 & Epilepsy & 0.34 (0.06) & 0.28 (0.08) \\
E12 & Epilepsy & 0.43 (0.04) & 0.40 (0.08) \\
E13 & Epilepsy & 0.26 (0.11) & 0.46 (0.05) \\
E14 & Epilepsy & 0.47 (0.03) & 0.58 (0.07) \\
E15 & Epilepsy & 0.57 (0.03) & 0.58 (0.04) \\
H11 & Control & 0.60 (0.07) & 0.59 (0.07) \\
H12 & Control & 0.78 (0.04) & 0.72 (0.05) \\
H13 & Control & 0.64 (0.03) & 0.55 (0.06) \\
H14 & Control & 0.44 (0.03) & 0.48 (0.03) \\
H15 & Control & 0.43 (0.06) & 0.39 (0.03) \\
\hline
\multicolumn{2}{l}{Participant-level AUC, median (range)} & 0.20 (0.16--0.32) & 0.34 (0.28--0.52) \\
\hline
\end{tabular}